\documentclass[11pt]{article}

\usepackage[margin=1in]{geometry}

\usepackage{amsthm,amsmath,amssymb,enumitem,color}
\usepackage{authblk,setspace,booktabs,graphicx}
\usepackage[numbers,sort&compress]{natbib}
\usepackage{subcaption,comment}  
\usepackage{hyperref} 

\usepackage{algorithm,algpseudocode}

\theoremstyle{plain}
\newtheorem{theorem}{Theorem}[section]

\newtheorem{lemma}[theorem]{Lemma}

\newtheorem*{lemma*}{Lemma}
\newtheorem*{theorem*}{Theorem}
\newtheorem*{claim*}{Claim}
\newtheorem*{remark*}{Remark}

\theoremstyle{plain}

\newtheorem{corollary}[theorem]{Corollary}
\theoremstyle{definition}

\newtheorem{assumption}[theorem]{Assumption}

\author[1]{Yiting Cao}
\author[1]{Chao Lan\thanks{Email: clan@ou.edu}}
\affil[1]{School of Computer Science, 
University of Oklahoma}
\date{}

\begin{document}

\title{A Model-Agnostic Randomized Learning 
Framework\\ based on Random Model Ensemble}

\maketitle

\begin{abstract}
Randomized machine learning algorithms have 
been studied for different hypothesis classes. 
In this paper, we propose a model-agnostic 
randomized learning framework based on random 
model ensemble (RME). Unlike most ML techniques 
that learn an optimal model 
from a given hypothesis class, RME randomly 
samples models from the class and learns 
their optimal linear ensemble. Our main argument 
is that the ensemble optimization is often 
cheaper than individual model optimization, 
primarily because the former is always cast 
as a linear least squares problem whose 
cost has limited dependence on model complexity. 
Our theoretical analysis shows that the 
RME empirical error can decay polynomially 
in the number of sampled models. 
Experimental results demonstrate the 
efficiency of the proposed framework. 
\end{abstract}

\section{Introduction}

Randomized machine learning leverages 
randomness to improve computational efficiency.  
Example techniques include 
random projection \cite{vempala2005random}, 
random Fourier features for kernel methods 
\cite{rahimi2008random}, random decision 
tree learning \cite{geurts2006extremely}, 
and random neural network training \cite{huang2006extreme,needell2020random}. 
These techniques have been studied for 
decades and demonstrated outstanding  
efficiency boosts. 

We notice that most techniques are 
specifically designed for one hypothesis class, 
e.g., \cite{geurts2006extremely} 
accelerates tree learning by randomizing 
tree node split, \cite{rahimi2008random} 
accelerates kernel methods by approximating 
kernel function based on random Fourier 
features, 
and \cite{huang2006extreme}
speeds up neural network training by 
randomizing weight assignment for all 
except the output layer. A limitation 
of these model-specific designs is that 
they are not easily transferable to 
other hypothesis classes, which 
could increase the cost of related 
technical developments. 
Random projection \cite{vempala2005random} 
applies to any hypothesis class, as 
it focuses on reducing data dimension 
for faster downstream learning. 
However, it does not directly improve  
the efficiency of downstream learning, 
which may still (and often does) require 
individual model optimization. 
Together, these observations motivate 
the following question: 
\begin{center}
\it Could there be a model-agnostic 
randomized machine learning framework that \\
avoids individual model optimization 
while remaining effective? 
\end{center}

In this paper, we propose a model-agnostic 
randomized learning framework based on 
random model ensemble (RME). It randomly 
samples models from a given hypothesis class 
and learns their optimal linear ensemble, 
completely avoiding individual model optimization.
Our argument is that optimizing the 
ensemble is often much cheaper, for it 
is always cast as a linear least 
squares problem whose cost has limited 
dependence on model complexity. 
Our theoretical analysis shows that the 
RME empirical error can decay polynomially 
in the number of sampled models, 
partly verifying its effectiveness. 
In experiments, we evaluate RME with 
three basic but representative hypothesis 
classes, including kernel regression, 
decision tree and neural network. 
Results on real-world data demonstrate 
the efficacy of the new framework.

\section{Related Work}

\subsection{Random Fourier Feature}

Random Fourier Features (RFF) is designed 
to speed up kernel methods \cite{rahimi2008random}. 
It approximates kernel functions using inner 
products of explicit feature vectors generated 
through random Fourier functions, and thus 
bypasses the need to work with the Gram 
matrix. 
With $n$ training instances and $k$ random features, 
RFF reduces the typical time complexity of learning 
a kernel machine from $O(n^3)$ to $O(nk^2)$, where 
$k$ is often smaller than $n$. Because of its outstanding 
efficiency, RFF has been intensively studied in 
the past, e.g., \cite{yang2012nystrom,szabo2015optimal,rudi2017generalization,avron2017random,li2017linearized,li2019towards}. 

Since RFF is designed to approximate kernel 
function and consequently avoid the 
computation or operation with a 
corresponding Gram matrix, it is unclear 
how it may be used to accelerate 
the learning of non-kernel machines that 
do not necessarily work with Gram matrices, 
such as some neural networks and decision trees. 
RME applies to 
both kernel and non-kernel machines. 

\subsection{Random Vector Functional Link}

Random Vector Functional Link (RVFL) is designed 
to speed up multi-layer perceptron learning 
\cite{pao1994learning,igelnik1995stochastic}. 
It only optimizes the weights for the output layer, 
while randomly assigning other weights. 
With $n$ training instances and $m$ neurons 
connecting to the output layer, RVFL can efficiently 
learn the network in $O(n m^2)$ time. Although 
proposed in the last century, this 
technique has been
regaining research interest in recent years 
\cite{zhang2016comprehensive,needell2020random,
gallicchio2020deep}. 

Since RVFL distributes randomness 
based on a specific network architecture, 
it is unclear how it may be used to accelerate 
the learning of models without such 
architecture, e.g., decision trees. 
RME applies to both network 
and non-network models. Interestingly, 
when applied to a multi-layer perceptron, 
RME can be 
viewed as applying the RVFL principle on a specially 
constructed network. We make detailed comparisons 
in Section 5.2 and Figure \ref{fig:RHSSMLP}.

\subsection{Extra Tree}

Extra tree is designed to speed up tree 
learning \cite{geurts2006extremely}. 
It randomly selects features to split nodes 
when generating a tree model, and outputs 
an average of multiple generated trees 
as the prediction model.\footnote{The 
general extra tree finds the optimal 
feature among $K$ randomly selected 
candidates for node splitting. 
When $K = 1$, it is equivalent to 
random feature selection for node splitting, 
which is called \textit{totally 
randomized tree} in \cite{geurts2006extremely}. } 
By avoiding the search of optimal 
features for node splitting, extra tree 
is shown to be more efficient than standard 
tree learning and has received successful 
applications \cite{6266708,maier2015extra}. 

Similar to RFF and RVFL, it is unclear 
how the random node splitting idea 
of extra tree can be used to accelerate 
the learning of non-tree models. 
RME applies to both tree and non-tree models. 
For the former, RME uses the same method 
as extra tree to randomly sample models, but 
then learns an optimal weighted average 
of these models instead of using 
their regular average. 

From the tree ensemble perspective, RME 
and extra tree are both connected to random forest. 
The latter is a powerful non-randomized 
tree learning method, which also averages 
multiple trees but each tree finds optimal 
features (from a sub-pool) to split nodes. 
We do not expect randomized tree learners 
to beat random forest in accuracy, and 
our experimental results suggest they 
provide good approximation in accuracy while 
being significantly more efficient. 

In light of the above discussion, we also 
notice some connection between RME and 
boosting. The latter also aims to find 
an optimal weighted average of models, 
but has a fundamental difference that 
each model is optimized and models are 
rarely i.i.d. In contrast, RME randomly 
samples each model (thus much more 
efficient) and the models are i.i.d. 

\subsection{Random Projection}

Random Projection (RP) can be used 
for dimensionality reduction. 
It maps a set of 
data into a lower dimensional feature space 
through randomly generated linear projections 
\cite{vempala2005random}.  
Compared to other reduction methods, 
RP is more efficient in that it avoids 
the search of optimal projections which 
often has a high time complexity 
such as $O(p^3)$ for $p$ input features 
in PCA. Besides, it is proved that data 
distortion in the randomly projected  
feature space is likely bounded \cite{arriaga2006algorithmic} 
and thus RP will not significantly compromise   
the performance of downstream learning 
\cite{fradkin2003experiments,maillard2012linear, durrant2013sharp}. 

Although RP is model-agnostic for 
downstream learning, it does not directly 
address the efficiency of the downstream 
learner. 
For example, after using RP to reduce 
feature dimension, learning a kernel 
regression still takes $O(n^3)$ time 
with $n$ training instances and  
RVFL still takes $O(n m^2)$ time with $m$ 
hidden neurons, which are the major challenges 
in scaling up these algorithms. 
RME directly speeds up downstream 
learning, by replacing model optimization 
with ensemble optimization. 
An interesting connection is that, when 
applied to the linear hypothesis class, 
RME can be viewed as RP followed by the 
learning of a linear model. 

From a broader randomized feature projection  
perspective, another line of related work is 
randomized kernel locality sensitive hashing (R-KLSH) 
\cite{garg2019kernelized,garg2019nearly}. 
It designs randomized hash functions to 
generate binary features, then optimizes 
them for label prediction, 
and finally uses them to 
train a random forest. 
R-KLSH and RP have two fundamental differences. 
First, RP features are random while 
R-KLSH features are semi-random since they 
are post-optimized for prediction. 
Second, RP speeds up learning by generating 
fewer features, whereas R-KLSH often needs to generate 
redundant features and achieves speedup based 
on the binary property of these features that 
can be efficiently exploited by tree models 
-- from this perspective, R-KLSH is tailored 
for tree models.

\section{The Random Model Ensemble Framework}

The proposed RME framework is presented in 
Algorithm \ref{fw0}. It has extremely 
simple steps: randomly sample models 
from a given hypothesis class, evaluate 
their predictions on training data, 
and learn their optimal linear 
ensemble based on the evaluations.  
The sampling distribution depends 
on the hypothesis class, and we 
give three examples in Section 
\ref{sec:application}. 

Once an RME model $f$ is obtained, 
we can apply it on a testing point $z$ 
by first evaluating $h_{1}(z), \ldots, h_{k}(z)$ 
and then computing the predicted label as 
$f(z) = \alpha_1 h_1(z) + \ldots + \alpha_k h_k(z)$. 

For RME, the only optimization task is 
(\ref{eq:RHSS_opt}), which is a 
linear least squares problem that
can be solved in $O(n k^2)$ time 
given $n > k$. What makes RME attractive 
is that this time does not depend on 
how complex the hypothesis class is. 
Another source of time cost is the 
evaluation of model predictions 
(Step 2), which is negligible 
for many hypothesis classes. 

\begin{algorithm}[t!]
\renewcommand{\algorithmicrequire}{\textbf{Input:}}
\renewcommand{\algorithmicensure}{\textbf{Output:}}
\caption{The RME Framework}
\begin{algorithmic}[1]
\vspace{2.5pt}
\Require hypothesis class $H$, 
sampling distribution $D$, parameter $k$, 
training set $(x_1, y_1), \ldots, (x_n, y_n)$ 
where $x_i$ is the $i$th instance and 
$y_i$ is its label. 
\vspace{5pt}
\State Independently sample $h_{1}, 
\ldots, h_{k} \in H$ based on $D$. 
\vspace{5pt}
\State Calculate $\tilde{h}_{i} = [h_i(x_1), 
\ldots, h_i(x_n)]^T$ for each $h_i$, 
$i = 1, \ldots, k$. 
\vspace{5pt}
\State Set $\tilde{y} = [y_1, \ldots, y_n]^T$ 
and optimize ensemble coefficients 
$\alpha_{1}, \ldots, \alpha_{k} 
\in \mathbb{R}$ by solving 
\begin{equation}
\label{eq:RHSS_opt}
\min_{\alpha_1, \ldots, \alpha_k} 
\parallel \sum_{i=1}^{k} \alpha_{i} 
\tilde{h}_i - \tilde{y} \parallel^2.
\end{equation}
\Ensure Prediction Model 
$f = \sum_{i=1}^{k} \alpha_{i} h_{i}$. 
\end{algorithmic} 
\label{fw0}
\end{algorithm}

\section{Theoretical Analysis of RME}
\label{sec:theory}

In this section, we examine the theoretical 
properties of RME from the perspective of 
subspace approximation, i.e., RME can be 
viewed as approximating a fixed point 
in a high dimensional space using 
a randomly sampled subspace. 
In the following, we first introduce 
a few tools, some borrowed from the literature 
of metric entropy and random matrices and some 
developed by ourselves (with proofs given in the appendix).  Then, we present the main 
results and discuss their implications. 

\subsection{Preliminaries}

Our analysis will be performed on \textit{Grassmannian}. 
Let $G_{n,\ell}$ be the {Grassmannian}
consisting of all the $\ell$-subspaces of $\mathbb{R}^n$. The distance between 
any two $U, V \in G_{n, \ell}$ is measured by 
\begin{equation}
d_{G,r}(U,V) := \Delta(U\cap S_r, V\cap S_r), 
\end{equation}
where $\Delta(X, Y) = \max 
\{\sup_{x \in X} \inf_{y \in Y} \|x - y\|, 
\sup_{y \in Y} \inf_{x \in X} \|x - y\|\}$ 
is the Hausdorff distance, $\|\cdot \|$ 
is the $\ell_2$ norm, 
and $S_r$ is an $(n-1)$-dimensional 
sphere (centered at the origin) 
with radius $r$. It has been 
shown that $d_{G,r}$ is also a metric 
\cite[Remark 5]{szarek1982nets}. 

Our next tool is covering number. 
Let $N_{\varepsilon}$ be the $\varepsilon$-covering 
number of $G_{n, \ell}$ w.r.t. $d_{G, r}$, 
which is defined as the smallest number of 
$\varepsilon$-balls whose union contains 
$G_{n,\ell}$, i.e., 
\begin{equation}
\label{eq:defCoverNo}
N_{\varepsilon} := \min \{ m: 
\exists U1, \ldots, U_m, \cup_{i=1}^{m} 
B_{\varepsilon}(U_i) \supseteq G_{n, \ell}\},  
\end{equation}
where $U_1, \ldots, U_m \in G_{n, \ell}$ 
and $B_{\varepsilon}(U_i) = \{ V \in G_{n, 
\ell} \mid d_{G, r}(U_i,V) \leq \varepsilon\}$ 
is an $\varepsilon$-ball centered at $U_i$ 
with radius $\varepsilon$; 
the set $B_{\varepsilon}(U_1), \ldots, B_{\varepsilon}(U_{N_{\varepsilon}})$ 
is called an $\varepsilon$-covering of $G_{n, \ell}$. 
The following $N_{\varepsilon}$ bound is 
a scaled version of 
\cite[Proposition 8 and Remark 9]{szarek1982nets}, 
later generalized in \cite{szarek1997metric}. 

\begin{lemma} 
\label{lem:coveringnumber}
There exist universal constants $c, C$ such that \begin{equation}
\left(\frac{cr}{\varepsilon}\right)^{\ell 
(n-\ell)} \leq N_{\varepsilon} 
\leq \left(\frac{Cr}{\varepsilon}
\right)^{\ell(n-\ell)},  
\end{equation}
for any $\varepsilon \in (0, \sqrt{2} r]$.    
\end{lemma}

Our analysis involves the distance 
from a subspace to a set.
Inspired by the Kolmogorov n-width theory \cite{pinkus2012n}, we 
define the distance from a subspace $U \in G_{n, \ell}$ 
to a finite set $A \subseteq \mathbb{R}^n$ as
\begin{equation}
\label{eq:def_dS}
d_S(A, U) := \sup_{a \in A} 
\inf_{u \in U} ||a - u||. 
\end{equation}

We remark that $\inf_{U \in G_{n, \ell}} d_{S}(A, U)$ 
is the Kolmogorov $\ell$-width of $A$ in $\mathbb{R}^n$, 
and its value is zero whenever the cardinality of $A$ 
is no greater than $\ell$ -- the reason is that, 
in this case, all elements of $A$ must be contained 
in some $\ell$-subspace which is partly spanned 
by these elements. 

Below is a pseudo-triangle inequality 
based on the distance. Its proof is in Appendix \ref{appendix:lem_tri}.

\begin{lemma}
\label{lem_tri}
For any $U, V \in G_{n,\ell}$ 
and finite {$A \subseteq S_r$}, 
\begin{equation}
d_S(A, U) \leq d_S(A, V) + d_{G,r}(V, U). 
\end{equation} 
\end{lemma}

The subspace we analyze will be random, 
and is actually the row space of a random
matrix $\tilde{H}$ constructed as follows: 
let $H_{1}, \ldots, H_{k}$ be the
random hypotheses to be sampled by 
RME. Define 
\begin{equation}
\label{eq:H}
\tilde{H} := \begin{bmatrix}
H_1(x_1)& \ldots & H_1(x_n)\\
\vdots & \ddots & \vdots\\
H_k(x_1)& \ldots & H_k(x_n) 
\end{bmatrix} = 
\begin{bmatrix} 
\tilde{H}_{1:}\\
\vdots\\  
\tilde{H}_{k:} 
\end{bmatrix}, 
\end{equation}
where $\tilde{H}_{i:} = [H_i(x_1), 
\ldots, H_i(x_n)]$ is the $i_{th}$ 
row and $k < n$. 

Our analysis relies on the 
following property of $\tilde{H}$, 
which is from 
\cite[Theorem 5.58]{vershynin2010introduction}.

\begin{theorem}
\label{thm:matrixindep}
Let $M$ be an $n$-by-$k$ matrix ($n \geq k$) 
whose columns $M_{:i}$ are independent 
sub-Gaussian
{isotropic} random vectors 
in $\mathbb{R}^n$ with $||M_{:i}|| 
= \sqrt{n}$ almost surely.
Let $\sigma_{\min}$ be the smallest 
singular value of $M$. Then, 
for every $t \geq 0$,
\begin{equation}
\Pr \{\sigma_{\min} < \sqrt{n} - 
a \sqrt{k} - t\} \leq 2 \exp(-b t^2),  
\end{equation}
where $a, b > 0$ are 
constants depending only on the  
sub-Gaussian norm of the $M$ columns. 
\end{theorem}

Using the above theorem, we develop 
the following properties. The 
proof is in Appendix \ref{appendix:lem_HLI}. 

\begin{lemma}
\label{lem:matrixLI}
For the random matrix $\tilde{H}$ in (\ref{eq:H}), suppose the 
following conditions hold: (i) $H_1, \ldots, H_k$ are i.i.d., (ii) $\Sigma = \mathbb{E} [\tilde{H}_{i:}^T \tilde{H}_{i:}]$ is 
invertible, 
(iii) $\tilde{H}_{i:} \neq 0$ almost surely, 
and (iv) $g_i = \sqrt{n} 
\frac{\Sigma^{-1/2} \tilde{H}_{i:}^T}{
||\Sigma^{-1/2} \tilde{H}_{i:}^T||}$
is sub-Gaussian and isotropic. Then 

\vspace{5pt}\noindent 
(i) $\tilde{H}_{1:}, \ldots, 
\tilde{H}_{k:}$ are i.i.d.  

\vspace{5pt}\noindent 
(ii) There exist constants $a,b$ 
depending on the largest sub-Gaussian 
norm of $g_i$'s such that, for $\sqrt{n} 
> a \sqrt{k}$, a sample 
of $\tilde{H}$ has linearly independent rows 
with probability at least $1 - 2 e^{- b (\sqrt{n} - a \sqrt{k})^2}$.
\end{lemma}

Finally, we make the following assumption. 
\begin{assumption}
\label{assumption}
There exists an $\varepsilon$-covering set of 
$G_{n, \ell}$, $B_{\varepsilon}(U_1), \ldots, B_{\varepsilon}(U_{N_{\varepsilon}})$ for some 
$U_1, \ldots, U_{N_{\varepsilon}} \in G_{n, \ell}$, 
such that any $\ell$-dimensional row span of 
$\tilde{H}$ is uniformly distributed in 
$B_{\varepsilon}(U_1), \ldots, B_{\varepsilon}(U_{N_{\varepsilon}})$. 
\end{assumption}

We will analyze the prediction error of 
an RME model $f$. Let the empirical error on 
the training set $(x_1, y_1), \ldots, (x_n, y_n)$ be 
\begin{equation}
er_n(f) = \frac{1}{n} \sum_{i=1}^n [ {f}(x_i) - y_i ]^2, 
\end{equation}    
and the generalization error be 
\begin{equation}
er(f) = \mathbb{E}_{X,Y} [ {f}(X) - Y ]^2,  
\end{equation}    
where $X$ is a random data point 
and $Y$ is its label. 

\subsection{Main Results}

Our first result concerns empirical error. 

\begin{theorem}
\label{thm:ernf}
Consider Algorithm $\ref{fw0}$ with a fixed 
training set. Suppose $\tilde{H}$ in 
(\ref{eq:H}) satisfies the conditions 
in Lemma \ref{lem:matrixLI} 
and Assumption \ref{assumption}. Then, there 
exist constants $a, b, C > 0$ such that, 
for $\varepsilon \leq \frac{8||\tilde{y}||^2}{n}$ and $\sqrt{n} > a \sqrt{k}$, any  
model $f$ returned by the algorithm satisfies $er_n(f) \leq \varepsilon$ with probability at least $1 - \delta_1 - \delta_2$ 
over the random sampling of models, 
where $\delta_1 = 2 \exp(- b (\sqrt{n} 
- a \sqrt{k})^2)$ and 
$\delta_2 = \exp(- k (\frac{\sqrt{n 
\varepsilon}}{2C||\tilde{y}||})^{n-1})$. 
\end{theorem}

\begin{proof}
Our proof has four steps: (i) show the 
vectorized hypotheses are linearly independent 
with high probability; (ii) show $er_n(f)$ 
is bounded by some $d_{S}$; (iii) upper bound 
$d_{S}$; (iv) specify the probability for the 
upper bound to hold. 
Details are elaborated below. 

\vspace{10pt} \noindent 
\underline{(i) Specify the Probability 
of Linear Independence}

\vspace{5pt} \noindent 
Consider an event that $\tilde{h}_1, \ldots, 
\tilde{h}_k$ are linearly independent. 
Let $P_1$ be the probability that 
this event does not occur. 
Since $\tilde{h}_i$ is a sample of $\tilde{H}_{i:}$, 
Lemma \ref{lem:matrixLI} suggests that, 
if $\sqrt{n} > a \sqrt{k}$, 
\begin{align}
\label{eq:P1bound}
P_{1} \leq 2 \exp(- b (\sqrt{n} 
- a \sqrt{k})^2),  
\end{align}
for some constants $a, b$.
The rest of the analysis will assume 
that the event occurs. 

\vspace{10pt} \noindent 
\underline{(ii) Bound $er_n(f)$ by 
$d_{S}(\tilde{Y}, \tilde{V}_i)$.}

\vspace{5pt} \noindent 
Let $\ell$ be a positive integer 
(to be specified later) and evenly divide 
$\tilde{h}_i$'s into $m = k/\ell$ 
groups. We assume $k/\ell$ is an integer 
for convenience; otherwise, the remainder 
can be removed before analysis.  

By the independence assumption 
inherited from (i), each group 
of $\tilde{h}_i$'s spans an $\ell$-subspace. 
Let $\tilde{V}_{1}, \ldots, \tilde{V}_{m} 
\in G_{n,\ell}$ be the $\ell$-subspaces 
spanned by the $m$ groups, respectively. 

Our main insight is that RME performs no worse 
than using one of the $\tilde{V}_{i}$'s to approximate 
the target set $\tilde{Y} = \{ \tilde{y}\}$ (which 
only contains one element $\tilde{y}$). 
The reason is as follows: without loss 
of generality, suppose $\tilde{V}_{1}$ 
is spanned by the first $\ell$ sampled 
models $\tilde{h}_1, \ldots, \tilde{h}_\ell$. 
Then, $\sum_{i=1}^\ell \alpha_i \tilde{h}_i$ 
represents an arbitrary point in $\tilde{V}_{1}$ 
and thus 
\begin{equation}
\min_{\alpha_1, \ldots, \alpha_\ell} 
||\sum_{i=1}^\ell \alpha_i \tilde{h}_i - \tilde{y}|| 
= \min_{\tilde{h} \in \tilde{V}_1} 
|| \tilde{h} - \tilde{y}||
= \sup_{\tilde{y} \in \tilde{Y}} 
\min_{\tilde{h} \in \tilde{V}_1} 
|| \tilde{h} - \tilde{y}|| = d_{S}(\tilde{Y}, \tilde{V}_1). 
\end{equation}
Further, by definition it is easy to verify that 
\begin{equation}
\label{eq:HSrelation}
er_n(f) = \min_{\alpha_1, \ldots, \alpha_k} 
\frac{1}{n} ||\sum_{i=1}^k \alpha_i 
\tilde{h}_i - \tilde{y}|| ^2
\leq \min_{\alpha_1, \ldots, \alpha_\ell} 
\frac{1}{n} ||\sum_{i=1}^\ell \alpha_i 
\tilde{h}_i - \tilde{y}|| ^2
= \frac{1}{n} [d_{S}(\tilde{Y}, \tilde{V}_1)]^2. 
\end{equation} 
This suggests that, 
to upper bound $er_n(f)$, it suffices 
to upper bound $d_{S}(\tilde{Y}, \tilde{V}_1)$. 

\vspace{10pt} \noindent 
\underline{(iii) Bound $d_{S}(\tilde{Y}, \tilde{V}_1)$.}

\vspace{5pt} \noindent 
Define 
\begin{equation}
V_* = \arg\min_{V \in G_{n, \ell}} 
d_{S}(\tilde{Y},V).    
\end{equation}
Since the cardinality of $\tilde{Y}$ is 1 
and $\ell \geq 1$, the remark 
below (\ref{eq:def_dS}) implies that 
\begin{equation}
d_{S}(\tilde{Y}, V_*) 
= \min_{V \in G_{n,\ell}} 
d_S(\tilde{Y},V) = 0.
\end{equation}
Next, let $r = ||\tilde{y}||$, 
which implies $\tilde{y} \in S_r$ 
and $\tilde{Y} \subseteq S_r$. 
Then, Lemma \ref{lem_tri} implies that 
\begin{align}
\label{eq:step3a}
d_{S}(\tilde{Y}, \tilde{V}_1) 
\leq d_{S}(\tilde{Y}, V_*) 
+ d_{G, r}(V_*, \tilde{V}_1) 
= d_{G, r}(V_*, \tilde{V}_1). 
\end{align}

It remains to bound $d_{G,r}(V_*, \tilde{V}_1)$. 
We will do so by applying results on Grassmannian. 

Recall $N_{\varepsilon}$ is the 
covering number of $G_{n, \ell}$, 
and let $B_{\varepsilon}(U_1), \ldots, 
B_{\varepsilon}(U_{N_{\varepsilon}})$ 
be the $\varepsilon$-covering  
in Assumption \ref{assumption}. 
By definition, $V_{*}$ must fall in one 
of these balls -- without loss of generality, 
assume $V_* \in B_\varepsilon(U_{1})$. 
Now, if $\tilde{V}_1$ also falls in 
$B_\varepsilon(U_{1})$, by the triangle 
inequality for metric $d_{G,r}$, 
\begin{equation}
\label{eq:step3b}
d_{G,r}(\tilde{V}_1, V_*) 
\leq d_{G,r}(\tilde{V}_1, U_1) 
+ d_{G,r}(U_1, V_*) \leq 2 \varepsilon.    
\end{equation}
Plugging (\ref{eq:step3a}, \ref{eq:step3b}) 
back into (\ref{eq:HSrelation}), we have 
\begin{equation}
\label{eq:dHbound}
er_n(f) \leq \frac{1}{n} (4 \varepsilon^2).  
\end{equation}
We are interested in $\varepsilon' = 
(4 \varepsilon^2)/n$, which implies 
\begin{equation}
\label{eq:swepsilon}
\varepsilon = \sqrt{\varepsilon' n} / 2.     
\end{equation}
In the following, we will continue 
working with $\varepsilon$ and plug 
in $\varepsilon'$ at the end.

\vspace{5pt} \noindent 
\underline{(iv) Specify the High 
Probability for the Upper Bound} 

\vspace{5pt} \noindent 
It remains to specify the probability 
for (\ref{eq:dHbound}) to hold. This 
is essentially the chance that 
$\ell$ models sampled by RME 
span an $\ell$-subspace 
$\tilde{V}_i$ which falls 
in the ball containing $V_*$.

By Assumption \ref{assumption}, 
$\tilde{V}_i$ has equal chance 
of falling in each of the balls 
in the covering set. 
Thus, the chance it falls outside the 
ball containing $V_*$ 
is $1 - 1/N_{\varepsilon}$. 

Further, the chance for all independent 
$\tilde{V}_1, \ldots, \tilde{V}_m$ 
to fall outside $B_\varepsilon(U_{1})$ is 
$P_{2} = \left(1 - 1/ N_{\varepsilon}\right)^m$.
(Recall that we have split $k$ sampled 
models into $m$ groups, each spanning 
an $\ell$-subspace $\tilde{V}_i$. 
The conclusion in Step (iii) only fails 
if all of these subspaces fall outside 
the ball containing $V_*$.) 

By Lemma \ref{lem:coveringnumber} and 
(\ref{eq:swepsilon}), for $\varepsilon 
\leq \sqrt{2} r$, there exists 
a constant $C$ such that 
\begin{align}
\label{eq:upboundP2}
P_{2} = 
\left(1 - 1/ N_{\varepsilon}\right)^m 
\leq \exp(-\frac{m}{N_{\varepsilon}}) 
\leq \exp(-\frac{k}{\ell}
\left(\frac{\varepsilon}{Cr}\right)^{
\ell(n -\ell)}) 
= \exp(-\frac{k}{\ell}
(\frac{\sqrt{n \varepsilon'}}{2Cr})^{
\ell(n -\ell)}).  
\end{align}
Now we pick $\ell$. 
Simple analysis shows the 
right side of (\ref{eq:upboundP2}) 
is minimized by $\ell = 1$. Then 
\begin{align}
\label{eq:upboundP3}
\begin{split}
P_{2} \leq \exp(- k 
(\frac{\sqrt{n \varepsilon'}}{2Cr})^{(n-1)}).   
\end{split}
\end{align}

Finally, combining the failure 
probability bounds (for $P_1$ 
and $P_2$) through a union bound, 
replacing the notation $\varepsilon' 
\to \varepsilon$ and plugging in the choice 
$r = ||\tilde{y}||$ proves the theorem. 
\end{proof}

\subsubsection{Implications} 

In Theorem \ref{thm:ernf}, the performance 
guarantee depends on $\delta_1$ and $\delta_2$.
In the following, we discuss how each 
term is impacted by $k$, which is the 
main hyper-parameter of the RME framework. 

\begin{itemize}
\item $\delta_1 = 2 \exp(- b (\sqrt{n} 
- a \sqrt{k})^2)$ determines how likely the 
sampled models are linearly independent. 
Since $\sqrt{n} > a \sqrt{k}$ 
by assumption, which is needed for 
the applied Theorem \ref{thm:matrixindep} 
and thus our Theorem \ref{thm:ernf} to 
be informative, increasing $k$ increases $\delta_1$ and weakens the guarantee. 
\item $\delta_2 = \exp(- k (\frac{\sqrt{n 
\varepsilon}}{2C\|\tilde{y}\|})^{n-1})$ 
describes how well the model ensemble approximates the true label. 
As $k$ increases, $\delta_2$ decays 
exponentially and thus strengthens 
the guarantee. When $\delta_2$ and $n$ are 
fixed, increasing $k$ leads to a polynomial decay of $\varepsilon$. Such decay is consistent 
with some results in the literature, 
including the kernel approximation error 
decay in RFF with $k$ random features \cite{rahimi2008random} and the 
estimation variance decay in 
bagging with $k$ base estimators 
\cite[Section 15.2]{hastie2009elements}. 
This partly suggests 
the statistical efficiency of RME, 
although our specific rate appears 
slower due to the extra power term $n-1$. 
\end{itemize}

Overall, there is a tradeoff in the 
performance guarantee: increasing 
$k$ improves the ensemble performance 
(through $\delta_2$) but also weakens 
the guarantee on such improvement 
(through $\delta_1$). 

Fortunately, $\delta_2$ is likely 
to dominate $\delta_1$ in practice, 
especially with large $n$ and small 
$k$. Moreover, we may drop $\delta_1$ 
if ideal model sampling distributions 
are used. The following corollary 
is a consequence of the 
well-known property that 
a Gaussian matrix has full rank 
with probability one. Based on 
this, $P_1$ in the proof argument 
(\ref{eq:P1bound}) has value 
zero so we can drop $\delta_1$ 
in the proof. 

\begin{corollary}
\label{cor:niceresult}
Suppose the assumptions in Theorem 
\ref{thm:ernf} hold and 
$\tilde{H}_{1:}, \ldots, \tilde{H}_{k:}$ 
in (\ref{eq:H}) are i.i.d.  
$N(0,\Sigma)$. Then, $\tilde{H}$ has 
full rank with probability 
one, and any model $f$ returned 
by Algorithm $\ref{fw0}$
satisfies $er_n(f) \leq \varepsilon$ with
probability at least $1 -\delta$, where 
$\delta = \exp(- k (\frac{\sqrt{n 
\varepsilon}}{2C||\tilde{y}||})^{n-1})$. 
\end{corollary}

In the corollary, $\tilde{H}$ has full rank 
with probability one for the following reason:
$\Sigma$ is invertible by the 
assumptions of Theorem \ref{thm:ernf} 
and thus $Z = \tilde{H} 
\Sigma^{-1/2}$ has 
i.i.d. $N(0, I_n)$ rows -- this 
means $Z$ has i.i.d. Gaussian entries 
and thus has full rank with probability 
one. Since $\tilde{H}$ and $Z$ have 
the same row rank (because $\Sigma$ is 
invertible), $\tilde{H}$ also has full rank 
with probability one.

\subsubsection{Connection to Generalization Error}

Theorem \ref{thm:ernf} concerns empirical 
error. In this section, we connect it to 
generalization error. 

Our extension is based on the standard 
Rademacher complexity. 
Such complexity\footnote{Here we adopt the 
version (A) of Rademacher complexity with absolute value. 
Generalization guarantees stated with 
the version (B) that has no absolute value 
often remain valid because $B \leq A$, e.g., 
\cite[Theorem 11.3]{mohri2018foundations}.}  of a hypothesis 
class $H$ w.r.t. random inputs $x_1, \ldots, x_n$ 
is defined as
\begin{equation}
{\mathcal{R}}_{n}(H) =  
\mathbb{E}_{x} \mathbb{E}_{t} 
\sup_{h \in H} \frac{1}{n} \left| 
\sum_{i=1}^n t_{i} h(x_{i}) \right|,
\end{equation}
where $t_1, \ldots, t_n$ are independent 
random variables uniformly picked from 
$\{ -1, +1 \}$. 

Given two constants $k, M$, 
define the following hypothesis class    
\begin{equation}
F = \left\{ \sum_{i=1}^k \alpha_i 
h_i\ \mid\ h_i \in H,\ \alpha_i \in \mathbb{R},\ 
|\alpha_i| \leq M  \right\}.
\end{equation}
We develop the following relation between $\mathcal{R}_n(F)$
and $\mathcal{R}_n(H)$. Its proof is in 
Appendix \ref{appendix:thm_complexity}.  
\begin{theorem}
\label{thm:Rcomplexity}
For any finite $k, M, n > 0$, 
\begin{equation}
\mathcal{R}_{n}(F) = Mk \cdot \mathcal{R}_n(H). 
\end{equation}  
\end{theorem}

Combining this with standard generalization 
arguments e.g., \cite[Theorem 11.3]{mohri2018foundations}, 
we obtain the following generalization error bound 
for RME. 
\begin{theorem}
\label{thm:generalizationerror}
Consider Algorithm \ref{fw0}. 
Suppose there are constants 
$T, M, C_y > 0$, such 
that (i) $|h| \leq T$ for all $h \in H$, 
(ii) $|\alpha_i| \leq M$ for all $i$, 
and (iii) the true label lies in $[-C_y, C_y]$. 
Suppose training instances are sampled i.i.d. 
Then, any returned model $f$ satisfies
\begin{equation}
er(f) \leq er_n(f) + 4 C_\ell Mk  
\mathcal{R}_{n}(H) + C_\ell^2 
\sqrt{\frac{\log \frac{1}{\delta}}{2n}}, 
\end{equation}
with probability at least $1 - \delta$ 
over the random choice of training instances, 
where $C_\ell = MTk + C_y$. 
\end{theorem}

To better interpret this result, 
consider the setting in Corollary 
\ref{cor:niceresult} which implies that 
$er_n(f) \leq \frac{4 C^2 ||\tilde{y}||^2}{n} 
(\frac{1}{k} \log 
\frac{1}{\delta})^{\frac{2}{n-1}}$. 
Plugging this into Theorem 
\ref{thm:generalizationerror}, 
the generalization error bound becomes 
\begin{equation}
\label{eq:upperbound}
\frac{4 C^2 ||\tilde{y}||^2}{n} 
(\frac{1}{k} \log \frac{1}{\delta})^{\frac{2}{n-1}} + 4 C_\ell M k\, \mathcal{R}_{n}(H) + O(\frac{k^2}{\sqrt{n}}),  
\end{equation}
which holds with probability 
at least $1 - 2 \delta$.

Note that the 1st term bounds the 
empirical error of RME (which reflects 
how well the random model ensemble 
can approximate true labels), 
the 2nd term is the complexity 
penalty (which reflects how well 
empirical performance can generalize),  
and the 3rd term is the confidence term. 

With a fixed $k$, the new bound is 
often dominated by the 1st term 
as $n$ increases. 
The reason is threefold: (i) for the 1st term, 
it is typical that $||\tilde{y}||^2 = \Theta(n)$ 
and $(\frac{1}{k}\log\frac{1}{\delta})^{\frac{2}{n-1}} \to 1$ so this term remains $O(1)$; 
(ii) for the 2nd term, 
it is often that $\mathcal{R}_n(H) 
= O(\frac{1}{\sqrt{n}})$ e.g., 
\cite[Theorem 5.10]{mohri2018foundations}; 
(iii) the 3rd term has an $O(1/\sqrt{n})$ 
decay. This suggests that the generalization 
error of RME approaches its empirical 
error, which is a common phenomenon 
in machine learning. 

With a fixed $n$, different terms 
in the new bound are balanced by $k$, 
i.e., increasing it shrinks the 1st term 
but inflates the others. This suggests 
that sampling more models improves the approximation ability of RME but weakens 
its generalization ability. 
Moreover, standard derivative analysis 
suggests that, for large $n$, this new bound 
increases as $k$ increases, partly 
because the first term decays slowly in $k$. 
However, we believe this is an overly pessimistic implication caused by the looseness of our bound, because our experimental results demonstrate consistent performance improvement of RME as $k$ increases.  
How to tighten the bound remains an open question.

\section{Example Applications of RME}
\label{sec:application}

In this section, we demonstrate how to 
apply RME with three basic but representative 
hypothesis classes, with a focus on explaining 
the corresponding model sampling mechanisms. 

\subsection{Kernel Ridge Regression (KRR)}

Let $\phi$ be a feature mapping and 
$H_{\phi}$ be a set of linear models 
in the mapped space, defined as 
\begin{equation}
H_{\phi} = \left\{ \sum_{i=1}^{n} 
\beta_i \phi(x_i) \mid   
\beta_i \in \mathbb{R}\right\}.     
\end{equation}

Given a training set, standard KRR learns 
a model in $H_{\phi}$ by optimizing the $\beta_i$'s. 
This typically takes $O(n^3)$ time, which 
includes inverting the n-by-n kernel matrix.  

We propose RME based KRR (RME-KRR). 
It randomly samples models from $H_{\phi}$, 
each with its own $\beta_i$'s i.i.d. 
sampled from a proper distribution such 
as Gaussian. Suppose the $j_{th}$ model 
$h_j = \sum_{i=1}^{n} \beta_i^j \phi(x_i)$ 
has been sampled. Its prediction on the 
training set is 
\begin{equation}
\label{alg:RHSS_KRR}
\tilde{h}_j = [ h_j(x_1), 
\ldots, h_j(x_{n}) ]^T = 
K \cdot \vec{\beta}_j, 
\end{equation}
where $\vec{\beta}_j = [\beta_1^j, 
\ldots, \beta_n^j]^T$ and $K 
\in \mathbb{R}^{n \times n}$ 
is the standard kernel matrix. 

RME-KRR takes $O(n^2k)$ time to learn 
the ensemble. This includes $O(n^2)$ 
for computing the kernel matrix, 
$O(n^2k)$ for computing $k$ 
random models (each by multiplying 
the kernel matrix with a random 
vector), and $O(nk^2)$ for 
estimating the ensemble coefficients 
through least squares. 
This is more efficient than the $O(n^3)$ time 
of standard KRR (for inverting the kernel matrix), but less efficient than RFF 
\cite{rahimi2008random} which takes $O(n k^2)$ 
time with $k$ random features. 

\subsection{Multi-Layer Perceptron (MLP)}

Let $H_{\tau}$ be the set of MLPs of  
the same architecture $\tau$ that specifies 
the number of hidden layers, number of neurons 
per layer and choice of activation functions. 
Standard MLP learning is done through the 
back-propagation technique that iteratively 
refines network weights. 

We propose RME based MLP (RME-MLP). It randomly 
samples a network in $H_{\tau}$ by independently 
sampling all network weights from a proper 
distribution such as Gaussian. 

RME-MLP takes $O(n k^2)$ time to learn the ensemble, 
while its counterpart RVFL takes $O(n m_{\tau}^2)$ time 
with $m_{\tau}$ being the number of neurons in the 
last hidden layer -- the latter time is 
based on the fact that RVFL 
only optimizes weights for the output 
layer which is often cast as a linear 
least squares problem with $n$ data points 
and $m_{\tau}$ features. RME-MLP is not less 
efficient if $k = O(m_{\tau})$.

\begin{figure}[t!]
\centering
\begin{subfigure}[t]{.35\linewidth}
  \centering
  \includegraphics[width=\textwidth]{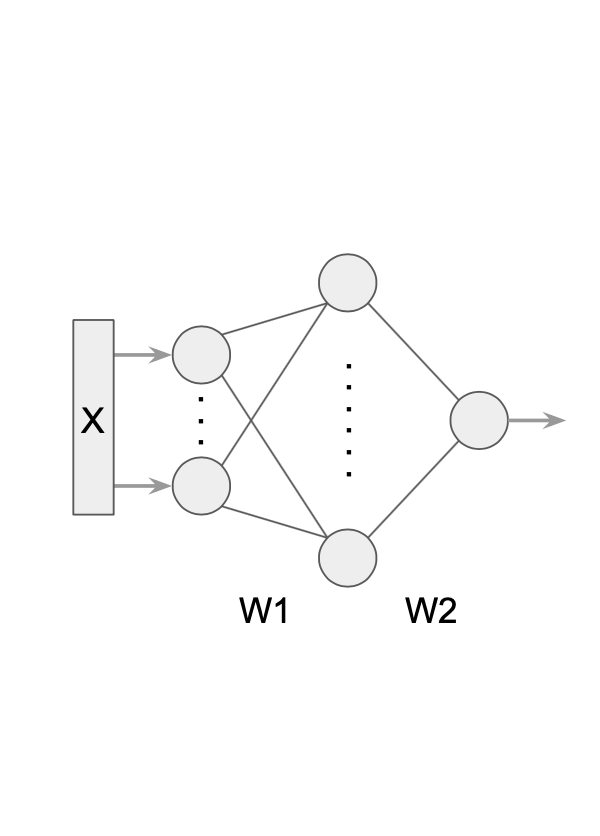}
  \caption{MLP/RVFL}
  \label{fig:MLPRVFL}
\end{subfigure}%
\hfill
\begin{subfigure}[t]{.35\linewidth}
  \centering
  \includegraphics[width=\textwidth]{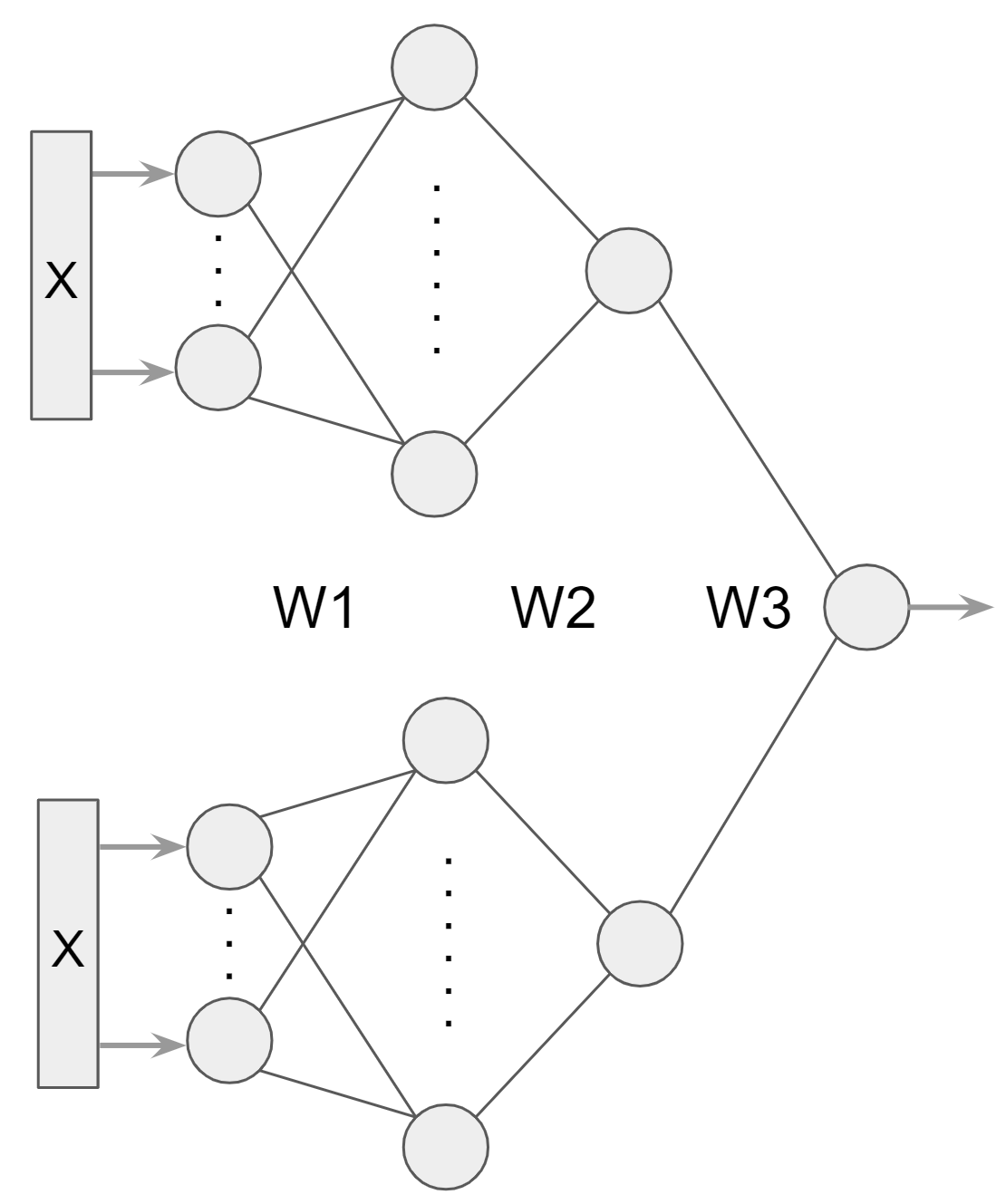}
  \caption{RME-MLP ($k = 2$)}
  \label{fig:RHSS}
\end{subfigure}
\caption{Architectures of MLP/RVFL and RME-MLP}
\label{fig:RHSSMLP}
\end{figure}

Interestingly, we can view RME-MLP as applying the 
RVFL principle on a network with special architecture,
as illustrated in Figure \ref{fig:RHSSMLP}. 
In this figure, \ref{fig:MLPRVFL} shows an MLP 
with a single hidden layer, where W1 denotes the 
set of weights for the input layer (i.e., between the 
input and hidden layers) and W2 denotes the set of 
weights for the output layer (i.e., between the hidden 
and output layers). \ref{fig:RHSS} shows the 
corresponding RME-MLP. It has $k$ blocks of randomly sampled MLPs, and combines them through 
an extra layer with weight set W3. 
The back-propagation technique 
optimizes W1 and W2, RVFL randomly 
sets W1 and optimizes W2, 
and RME-MLP randomly sets W1 
and W2 and only optimizes W3. 
This provides an intuitive explanation 
of why RVFL and RME-MLP are more efficient 
than back-propagation, and why RVFL and 
RME-MLP can have similar efficiency. 

\subsection{Decision Tree}

Let $H_\tau$ be the set of decision trees 
that can be generated based on a feature set 
$\tau$. Standard learning algorithms find 
optimal features in $\tau$ or its subset 
to split tree nodes. 

We propose RME based tree (RME-Tree). 
It randomly samples each tree model in $H_{\tau}$ 
using the same technique as extra tree \cite{geurts2006extremely}. The only  
difference in sampling is that we use a bootstrap 
sample of the training set to generate each tree, 
while extra tree uses the whole set.

RME-Tree has the same time complexity as 
extra tree since they apply the same 
technique to sample tree models. RME-Tree 
consumes extra time for learning an 
optimal ensemble of the models, whereas 
extra tree simply averages them. 
Both techniques are faster than 
standard tree learning since they 
avoid finding optimal features for 
node splits.

\section{Experiment}

We compare the performance of the proposed 
RME-KRR, RME-MLP and RME-Tree with their 
existing randomized counterparts on three 
public real-world datasets, namely, 
Communities and Crime (Crime), Adult and COMPAS. 
On each dataset, we use the first half of 
the instances for training and the other 
half for testing. To account for 
the randomness in the learners, 
we run each learner 20 times and 
report its average performance and 
standard deviation. We focus on reporting 
accuracy of the trained models (measured 
by RMSE) versus 
hyper-parameter $k$. In all figures, 
$k$ values are displayed on a logarithmic scale. 

The Python code of all experiments is available
at \url{https://github.com/yxc827/RME}. 

\subsection{Comparison with 
Existing Randomized Learners}

We design three sets of comparisons.  

\begin{figure}[t!]
\centering
\begin{subfigure}[t]{0.32\linewidth}\centering
\includegraphics[width=\linewidth]{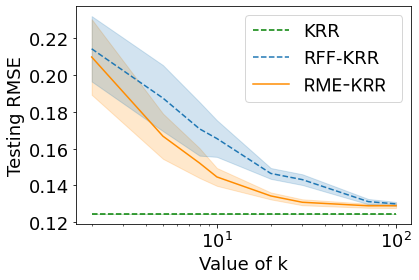}
\caption{RME-KRR on Crime}\label{krr_crime}
\end{subfigure}
\hfill
\begin{subfigure}[t]{0.32\linewidth}\centering
\includegraphics[width=\linewidth]{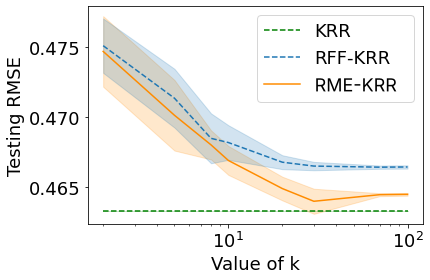}
\caption{RME-KRR on COMPAS}\label{krr_compas}
\end{subfigure}
\hfill
\begin{subfigure}[t]{0.32\linewidth}\centering
\includegraphics[width=\linewidth]{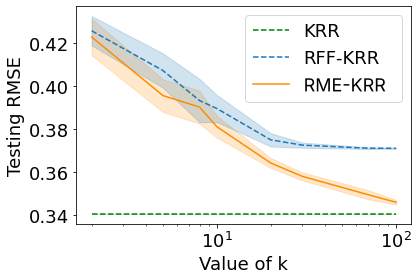}
\caption{RME-KRR on Adult}\label{krr_adult}
\end{subfigure}
\\[4pt]

\begin{subfigure}[t]{0.32\linewidth}\centering
\includegraphics[width=\linewidth]{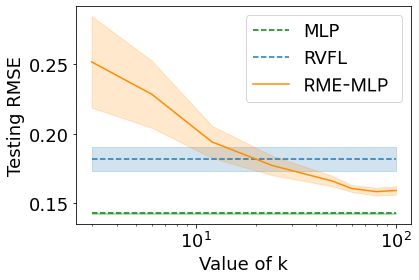}
\caption{RME-MLP on Crime}\label{mlpcrime}
\end{subfigure}
\hfill
\begin{subfigure}[t]{0.32\linewidth}\centering
\includegraphics[width=\linewidth]{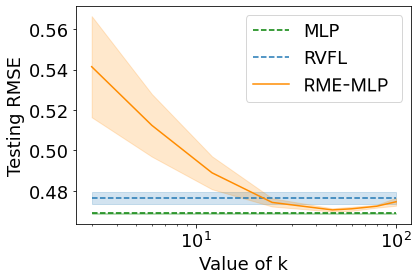}
\caption{RME-MLP on COMPAS}\label{mlpcompas}
\end{subfigure}
\hfill
\begin{subfigure}[t]{0.32\linewidth}\centering
\includegraphics[width=\linewidth]{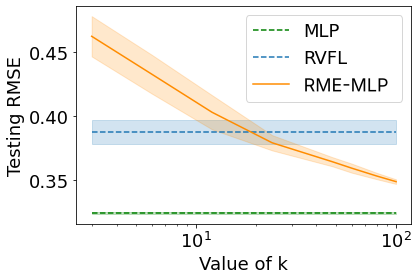}
\caption{RME-MLP on Adult}\label{mlpadult}
\end{subfigure}
\\[4pt]

\begin{subfigure}[t]{0.32\linewidth}\centering
\includegraphics[width=\linewidth]{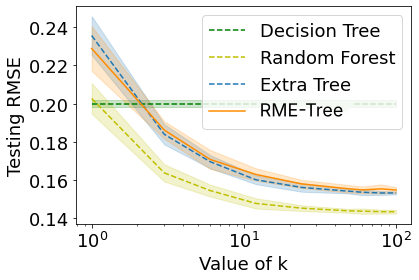}
\caption{RME-Tree on Crime}\label{crimetree}
\end{subfigure}
\hfill
\begin{subfigure}[t]{0.32\linewidth}\centering
\includegraphics[width=\linewidth]{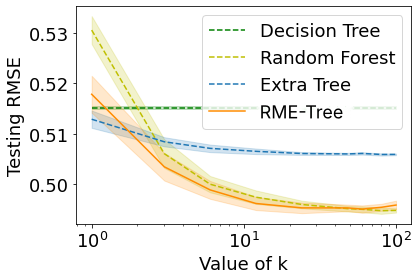}
\caption{RME-Tree on COMPAS}\label{compastree}
\end{subfigure}
\hfill
\begin{subfigure}[t]{0.32\linewidth}\centering
\includegraphics[width=\linewidth]{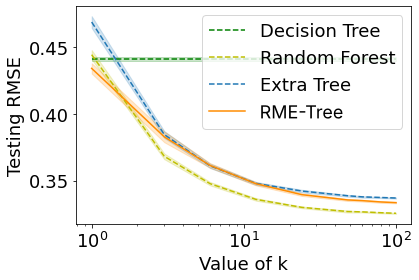}
\caption{RME-Tree on Adult}\label{adulttree}
\end{subfigure}
\caption{Performance of RME-based learning algorithms on three datasets.}
\label{fig:comparison}
\end{figure}

The first set compares RME-KRR with standard 
KRR and Random Fourier Feature based KRR (RFF-KRR). 
We use RBF kernel with width optimized to 1e-3. 
For RME-KRR, the hypothesis coefficients 
are sampled independently from $N(0,1)$. 
We chose this distribution only because 
it is common, and RME appears fairly 
robust across different sampling distributions 
(as demonstrated in the next section). 
Both KRR and RFF-KRR apply ridge regression, and 
the regularization coefficient is optimized to 0.1 
on Crime and 0.001 on the other two 
datasets. In this experiment, $k$ represents the 
number of sampled models for RME-KRR and the number 
of random features for RFF-KRR.  
Results are shown in Figure 
\ref{krr_crime}--\ref{krr_adult}. We see RME-KRR 
converges slightly faster than RFF-KRR, 
and converges to KRR at around $k = 100$. 

The second set compares RME-MLP with standard 
MLP and RVFL. Since RVFL is mainly designed 
for the single-hidden-layer architecture, we 
apply this architecture with 20 hidden neurons 
and ReLU activation function. 
For MLP and RVFL, the regularization coefficient 
is optimized to 10.  
For RME-MLP and RVFL, all non-optimized weights 
are independently sampled from $N(0,1)$. 
Results are shown in Figure 
\ref{mlpcrime}--\ref{mlpadult}. 
We see RME-MLP converges to MLP 
within $k=100$ and offers a better 
approximation of MLP than RVFL on all datasets. 

The third set compares RME-Tree with  
decision tree, extra tree and random forest. 
In this experiment, $k$ represents the number 
of sampled models for RME-Tree and 
the number of trees for extra tree and random forest. 
For RME-Tree, bootstrap sample size is set to 80\% 
of the original training set. Configurations of 
all other methods are set as default. 
Results are shown in Figure 
\ref{crimetree}--\ref{adulttree}. 
RME-Tree and extra tree both outperform 
decision tree as k increases within 100, and both well approximate the powerful 
random forest on two datasets. On COMPAS, 
RME-Tree slightly outperforms random forest. 

Figures \ref{fig:time_krr}--\ref{fig:time_tree} show the training 
time (measured in seconds) of all methods 
on Crime. 
We see those popular randomized learners 
RFF-KRR, RVFL and extra tree are indeed extremely 
efficient, followed by RME based learners. 
All randomized learners are a lot faster 
than standard learners. 

\subsection{Additional Experiment}

\begin{figure}[t!]
\centering
\begin{subfigure}[t]{0.32\linewidth}\centering
\includegraphics[width=\linewidth]{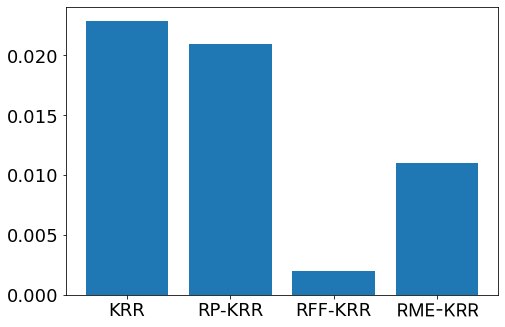}
\caption{Time of kernel machines}\label{fig:time_krr}
\end{subfigure}
\hfill 
\begin{subfigure}[t]{0.32\linewidth}\centering
\includegraphics[width=\linewidth]{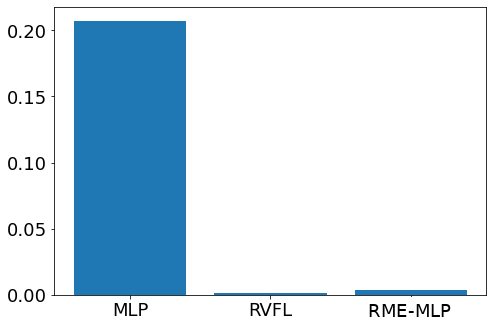}
\caption{Time of network models}\label{fig:time_mlp}
\end{subfigure}
\hfill 
\begin{subfigure}[t]{0.32\linewidth}\centering
\includegraphics[width=\linewidth]{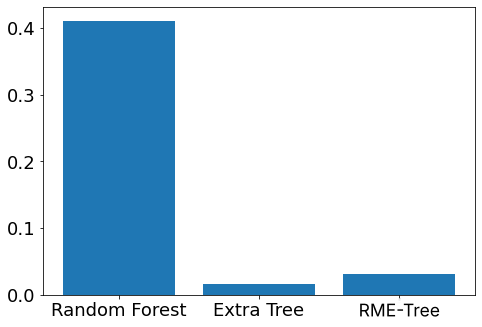}
\caption{Time of tree models}\label{fig:time_tree}
\end{subfigure}
\\[4pt]

\begin{subfigure}[t]{0.32\linewidth}\centering
\includegraphics[width=\linewidth]{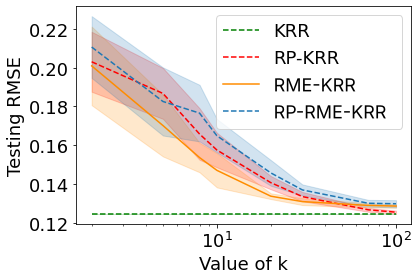}
\caption{Impact of RP}\label{fig:rp_krr}
\end{subfigure}
\hfill 
\begin{subfigure}[t]{0.32\linewidth}\centering
\includegraphics[width=\linewidth]{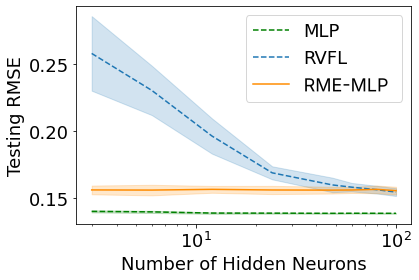}
\caption{Performance of network models}\label{fig:rvfl_T}
\end{subfigure}
\hfill 
\begin{subfigure}[t]{0.32\linewidth}\centering
\includegraphics[width=\linewidth]{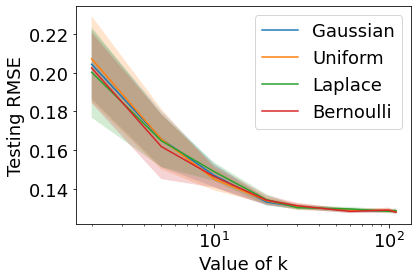}
\caption{Impact of sampling distribution}\label{fig:impact_sampling_krr}
\end{subfigure}
\caption{Training time and additional analyses.}
\label{fig:comparison2}
\end{figure}

In this section, we evaluate the performance 
of random projection (RP) for KRR on Crime. 
Two methods are tested, including (i) RP-KRR, 
which first applies RP and then applies KRR, 
and (ii) RP-RME-KRR, which first applies RP 
and then applies RME-KRR. In both methods, 
$k$ is the projected dimension of RP, and 
we fix the number of sampled models 
to 100 for RME-KRR. For RP, all projection 
entries are independently sampled from $N(0,0.01)$.
All other configurations are the same as 
in the previous section. 
Results are shown in Figure \ref{fig:rp_krr}. 
We see RP-KRR also offers a good approximation 
to KRR as $k$ increases. However, it does not 
speed up learning as much as RME-KRR 
(Figure \ref{fig:time_krr}). We also see 
RP-RME-KRR is not as efficient as other 
methods. Together, these results suggest that
RP does not improve learning efficiency as 
much as RME. 

Next, we evaluate RME-KRR with different model 
sampling distributions. With other configurations fixed, 
we test four distributions: Gaussian $N(0,1)$, 
uniform in $[-\sqrt{3}, \sqrt{3}]$, 
Laplace with zero mean and unit scale, 
and symmetric Bernoulli with $p=0.5$.
Results are shown in Figure 
\ref{fig:impact_sampling_krr}. 
We see the performance of RME is 
fairly robust across these distributions. 

Finally, we evaluate RVFL and RME-MLP 
across different network architectures. 
Specifically, we vary the number of hidden 
neurons, with $k=100$ for RME-MLP, 
and show results in Figure \ref{fig:rvfl_T}. 
We see RVFL improves as more hidden neurons 
are added, which is a known phenomenon. 
The impact on RME-MLP appears very limited, however.

\newcommand{\subfig}[3]{%
  \begin{subfigure}[t]{0.32\linewidth}\centering
    \includegraphics[width=\linewidth]{figure2/#1}
    \caption{#2}\label{#3}
  \end{subfigure}}

\section{Conclusion}

This paper presents random model ensemble (RME), 
the first model-agnostic randomized learning 
framework that completely avoids individual model optimization. 
Unlike the common practice of learning an optimal 
model from a given hypothesis class, RME randomly 
samples models from the class and only learns their 
optimal linear ensemble. Our theoretical analysis shows that the RME empirical error can decay polynomially in the number of sampled models, partly verifying its effectiveness. 
Experimental results demonstrate 
the efficacy of RME with three hypothesis 
classes across three real-world datasets. 

\section*{Acknowledgments}

We thank all anonymous reviewers for 
their insightful feedback for enhancing 
the quality of the paper. 
This paper is based upon work supported 
by the US National Science Foundation 
under Grant No. 2101936.

The arXiv version fixes some arguments 
with the assistance of Claude.

\bibliographystyle{plain}
\bibliography{reference}

\clearpage 
\appendix

\section{Proof of Lemma \ref{lem_tri}}
\label{appendix:lem_tri}

Lemma \ref{lem_tri}. For any $U, V \in 
G_{n,\ell}$
and finite {$A \subseteq S_r$}, 
\begin{equation}
d_S(A, U) \leq d_S(A, V) + d_{G,r}(V, U). 
\end{equation} 
\begin{proof}
Let $a \in A$, $u \in U$ and 
$v \in V$. There is 
\begin{equation}
\label{lem1_eq1}
|| a - u || \leq 
|| a - v || + || v - u ||. 
\end{equation}
Taking infimum of $u \in U$ 
on both sides of (\ref{lem1_eq1}) gives 
\begin{equation}
\label{lem1_eq2}
\inf_{u \in U}
|| a - u || \leq 
|| a - v || + \inf_{u \in U} || v - u ||. 
\end{equation}
Let $v_a = \arg\min_{v \in V} ||a - v||$. 
Taking infimum of $v \in V$ 
on both sides of (\ref{lem1_eq2}) gives 
\begin{align}
\label{lem1_eq3}
\begin{split}
\inf_{u \in U} || a - u ||  & = 
\inf_{v \in V} \inf_{u \in U} || a - u || \\
& \leq \inf_{v \in V} ( || a - v || 
+ \inf_{u \in U} || v - u || )\\ 
& \leq || a - v_a || + \inf_{u \in U} 
|| v_a - u ||\\ 
& = \inf_{v \in V} ||a - v|| + 
\inf_{u \in U} || v_a - u ||. 
\end{split}
\end{align}
Since $A \subseteq S_r$, $||a|| = r$. 
This implies $||v_a|| \leq r$,  
because by design $v_a$ is the orthogonal 
projection of $a$ onto $V$ and thus 
$||v_a|| = ||a|| \cos \theta \leq r$ 
where $\theta$ is the angle between 
$a$ and $v_a$.  

Now consider two cases. 
If $v_a = \vec{0}$, then 
the above implies 
\begin{align}
\label{eq:case1con}
\inf_{u \in U} || a - u ||  
\leq \inf_{v \in V} ||a - v|| 
\leq \inf_{v \in V} ||a - v||  
+ d_{G,r}(V, U). 
\end{align}
If $v_a \neq \vec{0}$, 
let $c_v = \frac{r}{||v_a||}$. 
Then $c_v \geq 1$ and
\begin{equation}
\label{lem1_eq3b01}
\inf_{u \in U} || v_a - u || 
= \frac{1}{c_v} \inf_{u \in U} 
|| c_v v_a - c_v u ||
\leq \inf_{u \in U} 
|| c_v v_a - c_v u ||
= \inf_{u \in U} || 
c_v v_a - u ||. 
\end{equation}
Since $||c_v v_a || 
= || r \cdot \frac{v_a}{||v_a||}|| 
= r$, we have $c_v v_a \in S_r$. 
Therefore, 
\begin{align}
\label{lem1_eq3b}
\inf_{u \in U} ||
c_v v_a - u ||
\leq \inf_{u \in U \cap S_r} 
|| c_v v_a - u ||
\leq \sup_{v \in V \cap S_r}  
\inf_{u \in U \cap S_r} || v - u ||
\leq d_{G,r}(V, U). 
\end{align}
Combining (\ref{lem1_eq3},\ref{lem1_eq3b},\ref{lem1_eq3b01}) yields 
\begin{equation}
\label{eq:case2con}
\inf_{u \in U} || a - u || 
\leq \inf_{v \in V} ||a - v||
+ d_{G,r}(V, U).
\end{equation}
Combining the same conclusion of 
both cases (\ref{eq:case1con}, 
\ref{eq:case2con}), and taking 
supremum of $a \in A$ on both 
sides of the conclusion proves the lemma. 
\end{proof}

\newpage 

\section{Proof of Lemma \ref{lem:matrixLI}}
\label{appendix:lem_HLI}

Lemma \ref{lem:matrixLI}. For the random matrix $\tilde{H}$ in (\ref{eq:H}), suppose the 
following conditions hold: (i) $H_1, \ldots, H_k$ are i.i.d., (ii) $\Sigma = \mathbb{E} [\tilde{H}_{i:}^T \tilde{H}_{i:}]$ is 
invertible, 
(iii) $\tilde{H}_{i:} \neq 0$ almost surely, 
and (iv) $g_i = \sqrt{n} 
\frac{\Sigma^{-1/2} \tilde{H}_{i:}^T}{
||\Sigma^{-1/2} \tilde{H}_{i:}^T||}$
is sub-Gaussian and isotropic. Then 

\vspace{5pt}\noindent 
(i) $\tilde{H}_{1:}, \ldots, 
\tilde{H}_{k:}$ are i.i.d. 

\vspace{5pt}\noindent 
(ii) There exist constants $a,b$ 
depending on the largest sub-Gaussian 
norm of $g_i$'s such that, for $\sqrt{n} 
> a \sqrt{k}$, a sample 
of $\tilde{H}$ has linearly independent rows 
with probability at least $1 - 2 e^{- b (\sqrt{n} - a \sqrt{k})^2}$.

\begin{proof}

Recall 
\begin{equation}
\tilde{H} := \begin{bmatrix}
H_1(x_1)& \ldots & H_1(x_n)\\
\vdots & \ddots & \vdots\\
H_k(x_1)& \ldots & H_k(x_n) 
\end{bmatrix} = 
\begin{bmatrix} 
\tilde{H}_{1:}\\
\vdots\\  
\tilde{H}_{k:} 
\end{bmatrix}, 
\end{equation}
where $\tilde{H}_{i:} = [H_i(x_1), 
\ldots, H_i(x_n)]$. 

\vspace{5pt} \noindent 
\underline{Proof of (i)}

\vspace{5pt} \noindent 
To show any two rows of $\tilde{H}$ 
have identical 
distribution is trivial because 
$H_i$'s are i.i.d. 
To show the rows are independent, 
let $\rho(x; E) = \{ h \in H: h(x) \in E \}$. 
Then, given two inputs $x, z$ 
that may or may not be identical, 
for any two output ranges $E_{1}, 
E_{2}$ and indices $i \neq j$, 
\begin{align}
\label{arg:matrix_statindep}
\begin{split}
\Pr\{ H_{i}(x) \in E_1, H_{j}(z) \in E_2 \} 
& = \Pr\{ H_{i} \in \rho(x; E_1), 
H_{j} \in \rho(z; E_2) \}\\ 
& = \Pr\{ H_{i} \in \rho(x; E_1)\} \cdot 
\Pr\{H_{j} \in \rho(z; E_2) \}\\
& = \Pr\{ H_{i}(x) \in E_1\} \cdot 
\Pr\{H_{j}(z) \in E_2 \}, 
\end{split}
\end{align}
where the second line follows 
from the 
independence assumption. The 
argument readily generalizes 
to all models and their inputs 
jointly, which implies that rows 
$[H_i(x_1), \ldots, H_{i}(x_n)]$ and 
$[H_j(x_1), \ldots, H_{j}(x_n)]$ are 
independent. This proves claim (i).

\vspace{5pt} \noindent 
\underline{Proof of (ii)}

\vspace{5pt} \noindent 
Recall $\Sigma = \mathbb{E} 
[\tilde{H}_{i:}^T \tilde{H}_{i:}]$ 
and $g_i = \sqrt{n} 
\frac{\Sigma^{-1/2} \tilde{H}_{i:}^T}{
||\Sigma^{-1/2} \tilde{H}_{i:}^T||}$. 
Define matrix $\tilde{G} 
:= [g_1, \ldots, g_k]^T$. 
It is clear that 
\begin{equation}
\label{eq:G2H}
\tilde{G} = 
\begin{bmatrix} 
g_1^T\\
\vdots\\  
g_k^T
\end{bmatrix} 
= 
\begin{bmatrix} 
\frac{\sqrt{n}}{|| 
\Sigma^{-1/2} \tilde{H}_{1:}^T||}
\tilde{H}_{1:} \Sigma^{-1/2}\\
\vdots\\  
\frac{\sqrt{n}}{|| 
\Sigma^{-1/2} \tilde{H}_{k:}^T||}
\tilde{H}_{k:} \Sigma^{-1/2} 
\end{bmatrix} 
= W_H 
\begin{bmatrix} 
\tilde{H}_{1:}\\
\vdots\\  
\tilde{H}_{k:}  
\end{bmatrix}
\Sigma^{-1/2} 
= W_H \tilde{H} \Sigma^{-1/2}, 
\end{equation}
where $W_H$ is a 
$k$-by-$k$ diagonal 
matrix with 
$\frac{\sqrt{n}}{||\Sigma^{-1/2} \tilde{H}_{1:}^T||}, \ldots, 
\frac{\sqrt{n}}{||\Sigma^{-1/2} \tilde{H}_{k:}^T||}$ 
on the diagonal.

In the following, we first argue that 
an $\tilde{H}$ sample has linearly 
independent rows if and only if 
the corresponding $\tilde{G}$ sample 
does. Then we specify the probability 
for the latter event to happen. 

First, since $\Sigma$ is invertible 
and $W_H$ is full-rank (almost surely), 
(\ref{eq:G2H}) suggests that $\tilde{H}$ 
and $\tilde{G}$ have the same rank. 
Further, since they are both wide, 
we conclude that a sample of $\tilde{H}$ 
has linearly independent rows if and 
only if the corresponding sample of 
$\tilde{G}$ does. 

Now we specify the probability for 
$\tilde{G}$ to have linearly independent 
rows. Recall that $g_i$ is a row of 
$\tilde{G}$ (and thus a column of 
$\tilde{G}^T \in \mathbb{R}^{n 
\times k}$). By assumption $g_i$ 
is sub-Gaussian and isotropic; 
by design $||g_i|| = \sqrt{n}$ 
and $g_i$'s are statistically independent. 
Then, applying Theorem \ref{thm:matrixindep} 
on $\tilde{G}^T$ suggests that its least 
singular value $\sigma'_{\min}$ satisfies
\begin{equation}
\label{eq:svbound}
\Pr \{\sigma'_{\min} < \sqrt{n} - 
a' \sqrt{k} - t\} \leq 2 \exp(-b t^2), 
\quad \forall t \geq 0, 
\end{equation}
for some constants $a', b$.

Now, pick a small enough $q 
> 0$ and set $t = \sqrt{n} - (a' 
+ q) \sqrt{k}$ (which remains 
nonnegative for small enough $q$). 
Then, $q \sqrt{k} = \sqrt{n} 
- a' \sqrt{k} - t$ and thus 
\begin{equation}
\begin{split}
\Pr \{\sigma'_{\min} = 0\} & \leq    
\Pr \{\sigma'_{\min} < q \sqrt{k}\}\\
& = \Pr \{\sigma'_{\min} < \sqrt{n} 
- a' \sqrt{k} - t\} \\
& \leq 2 \exp(-b t^2) \\
& = 2 \exp(-b \cdot 
[ \sqrt{n} - (a' + q) 
\sqrt{k}]^2), 
\end{split}
\end{equation}
where the third line follows 
from (\ref{eq:svbound}). 
Taking the limit $q \to 0$ 
on both sides yields 
\begin{equation}
\Pr \{\sigma'_{\min} = 0\} 
\leq 2 \exp(-b \cdot 
[ \sqrt{n} - a' \sqrt{k}]^2).
\end{equation}
The right side bounds the failure probability 
for a sample of $\tilde{G}$ to have 
linearly independent rows. 
Replacing notation $a'$ with 
notation $a$ proves claim (ii). 
\end{proof}

\section{Proof of Theorem \ref{thm:Rcomplexity}}
\label{appendix:thm_complexity}

Theorem \ref{thm:Rcomplexity}. 
For any finite $k, M, n > 0$, 
\begin{equation}
\mathcal{R}_{n}(F) = Mk \cdot \mathcal{R}_n(H). 
\end{equation}  
\begin{proof}
Recall 
\begin{equation*}
{\mathcal{R}}_{n}(H) =  
\mathbb{E}_{x} \mathbb{E}_{t} 
\sup_{h \in H} \frac{1}{n} \left| 
\sum_{i=1}^n t_{i} h(x_{i}) \right|    
\end{equation*}
and 
\begin{equation*}
F = \left\{ \sum_{i=1}^k \alpha_i 
h_i\ \mid\ h_i \in H,\ \alpha_i \in \mathbb{R},\ 
|\alpha_i| \leq M  \right\}.    
\end{equation*}

For compact presentation, we will omit subscripts 
in the expectation in $\mathcal{R}_n$, 
and use $\alpha$ and $h$ to denote the set of $\alpha_{1}, \ldots, \alpha_k$ and set of $h_1, \ldots, h_k$, respectively.

We first prove 
$\mathcal{R}_{n}(F) \leq Mk \mathcal{R}_n(H)$. 
This is true because 
\begin{align}
\label{rade_1}
\begin{split}
\mathcal{R}_{n}(F) 
= \mathbb{E} 
\sup_{f \in F} \frac{1}{n} \left| 
\sum_{i=1}^n t_{i} f(x_{i}) \right| 
& = \frac{1}{n} \mathbb{E}
\sup_{\alpha, h} \left| 
\sum_{i=1}^n t_i  \cdot \left( 
\sum_{j=1}^{k} 
\alpha_{j} h_{j}(x_i) \right) \right| \\ 
& = \frac{1}{n} \mathbb{E} \sup_{\alpha, h} \left| \sum_{j=1}^{k} \alpha_{j} \cdot \left( \sum_{i=1}^n t_i h_{j}(x_i) \right) \right|\\ 
 & \leq \frac{1}{n} \mathbb{E} \sup_{\alpha, h} 
\sum_{j=1}^{k} |\alpha_{j}| \cdot \left| 
 \sum_{i=1}^n t_i h_{j}(x_i) \right|\\
 & \leq \frac{1}{n} \mathbb{E} \sup_{\alpha, h} 
\sum_{j=1}^{k} M \cdot \left| 
 \sum_{i=1}^n t_i h_{j}(x_i) \right|\\
& = \frac{1}{n} \mathbb{E} 
\sum_{j=1}^{k} M \cdot \sup_{h_j} \left| 
 \sum_{i=1}^n t_i h_{j}(x_i) \right|\\
 & =  \sum_{j=1}^{k} M \cdot \frac{1}{n} 
\mathbb{E} \sup_{h_j} \left| 
 \sum_{i=1}^n t_i h_{j}(x_i) \right|\\ 
& = Mk \cdot \mathcal{R}_n(H), 
\end{split}
\end{align}
where the third line applies the triangle inequality (for any fixed $\alpha, h$), the fifth line follows from a supremum property 
that the sum and product 
of non-negative independent variables 
(which are functions of different 
$h_j$'s in our problem)
are maximized when these variables 
are respectively maximized; 
the sixth line is by the linearity 
of expectation. 

Next we prove
$\mathcal{R}_{n}(F) \geq Mk \mathcal{R}_n(H)$.
This is true because 
\begin{align}
\label{rade_2}
\begin{split}
\mathcal{R}_{n}(F) 
& = \frac{1}{n} \mathbb{E}
\sup_{\alpha, h} \left| 
\sum_{j=1}^{k} \alpha_{j} \cdot \left( \sum_{i=1}^n 
t_i h_{j}(x_i) \right) \right|\\ 
& \geq \frac{1}{n} \mathbb{E} \sup_{h} \left| 
\sum_{j=1}^{k} M \cdot \left( \sum_{i=1}^n 
t_i h_{j}(x_i) \right) \right|\\ 
& \geq \frac{1}{n} \mathbb{E} \sup_{h_j = h'} 
\left| \sum_{j=1}^{k} M \cdot \left( \sum_{i=1}^n t_i h'(x_i) \right) \right|\\
& = Mk \cdot \frac{1}{n} \mathbb{E} \sup_{h'} 
\left| {\sum}_{i=1}^n t_i h'(x_i) \right|\\
& = Mk \cdot \mathcal{R}_n(H), 
\end{split}
\end{align}
where the second line is obtained by setting 
$\alpha_1, \ldots,  \alpha_k$ to $M$ (i.e., 
$\sup_{\alpha} g(\alpha) \geq g(M)$ for 
a given function $g$); 
the third line is obtained by adding 
a constraint $h_1 = \ldots = h_k$ 
in the supremum; the fourth line 
follows from the same argument as 
the fifth line of (\ref{rade_1}). 

Combining (\ref{rade_1}) and (\ref{rade_2}) 
proves the theorem. 
\end{proof}

\section{Proof of Theorem \ref{thm:generalizationerror}}
\label{appendix:thm_finalgeneralization}

Theorem \ref{thm:generalizationerror}. 
Consider Algorithm \ref{fw0}. 
Suppose there are constants 
$T, M, C_y > 0$, such 
that (i) $|h| \leq T$ for all $h \in H$, 
(ii) $|\alpha_i| \leq M$ for all $i$, 
and (iii) the true label lies in $[-C_y, C_y]$. 
Suppose training instances are sampled i.i.d. 
Then, any returned model $f$ satisfies
\begin{equation}
er(f) \leq er_n(f) + 4 C_\ell Mk  
\mathcal{R}_{n}(H) + C_\ell^2 
\sqrt{\frac{\log \frac{1}{\delta}}{2n}}, 
\end{equation}
with probability at least $1 - \delta$ 
over the random choice of training instances, 
where $C_\ell = MTk + C_y$. 

\begin{proof}
Recall $F = \left\{ \sum_{i=1}^k \alpha_i 
h_i\ \mid\ h_i \in H,\ \alpha_i \in \mathbb{R},\ 
|\alpha_i| \leq M  \right\}$. 
Construct another hypothesis class 
\begin{equation}
F' = \left\{  \sum_{i=1}^k \alpha_i 
h_i\ \mid\ h_i \in H,\ \alpha_i \in 
\mathbb{R},\ |\alpha_i| \leq M, 
|h_i| \leq T \right\}.    
\end{equation}
By assumptions (i-ii), any model returned 
by Algorithm \ref{fw0} must fall 
in $F'$. Thus, we will focus on 
analyzing the guarantees on $F'$. 
By design, it is clear that 
$F' \subseteq F$ and therefore 
\begin{equation}
\label{eq:RnFp2RnH}
\mathcal{R}_n(F') \leq \mathcal{R}_n(F) 
= M k \mathcal{R}_n(H),    
\end{equation}
where the equality follows from 
Theorem \ref{thm:Rcomplexity}. 

We plan to apply \cite[Theorem 11.3]{mohri2018foundations} on $F'$. 
The original theorem establishes a
generalization bound for a non-negative 
loss function that is upper bounded 
and Lipschitz continuous. To apply it, we 
need to first specify the upper bound 
and corresponding Lipschitz constant. 

By design, any $f \in F'$ satisfies 
\begin{equation}
\label{eq:lastThm_fbound}
|f| = |\sum_{i=1}^k \alpha_i h_i |
\leq \sum_{i=1}^k |\alpha_i| | h_i |
\leq \sum_{i=1}^k M T  = MTk.
\end{equation}
Further, since the true label is 
bounded by $C_y$, for any instance 
$(x,y)$, we have 
\begin{equation}
|f(x) - y| \leq MTk + C_y =: C_\ell    
\end{equation}
and thus the squared loss on it satisfies 
\begin{equation}
g(f(x),y) := |f(x) - y|^2 \leq C_\ell^2.
\end{equation}
Accordingly, for any fixed $y$, 
squared loss $g(f(x),y)$ 
is Lipschitz in $f(x)$ with constant $2 C_\ell$. 

Now, applying \cite[Theorem 11.3]{mohri2018foundations} on $F'$, 
we conclude that with probability 
at least $1 - \delta$, the following 
holds for all $f \in F'$: 
\begin{equation}
er(f) \leq er_n(f) + 4 C_\ell\, 
\mathcal{R}_{n}(F') + C_\ell^2 
\sqrt{\frac{\log \frac{1}{\delta}}{2n}}.  
\end{equation}
Combining this with 
(\ref{eq:RnFp2RnH}) 
proves the theorem.
\end{proof}

\end{document}